\documentclass[conference]{IEEEtran}

\usepackage[utf8]{inputenc}
\usepackage[T1]{fontenc}
\usepackage[numbers,sort&compress]{natbib}
\usepackage{microtype}
\usepackage{graphicx}
\usepackage{booktabs}
\usepackage{amsmath}
\usepackage{amssymb}
\usepackage{amsfonts}
\usepackage{mathtools}
\usepackage{amsthm}
\usepackage{stmaryrd}
\usepackage{comment}
\usepackage{multirow}
\usepackage{wrapfig}
\usepackage{rotating}
\usepackage[normalem]{ulem}
\useunder{\uline}{\ul}{}
\usepackage{float,epsfig,xcolor}
\usepackage{placeins}
\usepackage{dblfloatfix}
\usepackage{enumitem}
\usepackage{algorithmic,algorithm}

\usepackage{bm}
\usepackage{array}
\usepackage{caption}
\usepackage{subfig}
\usepackage{tikz}
\usetikzlibrary{positioning,arrows.meta,shapes.geometric,fit,backgrounds}
\usepackage[hidelinks]{hyperref}

\usepackage[capitalize,noabbrev]{cleveref}

\usepackage{bm,amssymb,amsmath}

\makeatletter
\def\th@plain{%
  \thm@notefont{}
  \itshape 
}
\def\th@definition{%
  \thm@notefont{}
  \normalfont 
}
\makeatother

\def\1{\bm{1}}

\def\rd{{\textnormal{d}}}

\def\vzero{{\bm{0}}}

\def\vh{{\bm{h}}}

\def\vx{{\bm{x}}}
\def\vy{{\bm{y}}}
\def\vz{{\bm{z}}}

\def\mA{{\bm{A}}}

\def\mC{{\bm{C}}}
\def\mD{{\bm{D}}}

\def\mH{{\bm{H}}}
\def\mI{{\bm{I}}}
\def\mJ{{\bm{J}}}

\def\mR{{\bm{R}}}
\def\mS{{\bm{S}}}

\def\mW{{\bm{W}}}
\def\mX{{\bm{X}}}
\def\mY{{\bm{Y}}}
\def\mZ{{\bm{Z}}}

\DeclareMathAlphabet{\mathsfit}{\encodingdefault}{\sfdefault}{m}{sl}
\SetMathAlphabet{\mathsfit}{bold}{\encodingdefault}{\sfdefault}{bx}{n}

\def\sR{{\mathbb{R}}}

\newcommand{\softmax}{\mathrm{softmax}}

\def\Eqref#1{Equation~\eqref{#1}}

\newcommand{\PreserveBackslash}[1]{\let\temp=\\#1\let\\=\temp}
\newcolumntype{C}[1]{>{\PreserveBackslash\centering}p{#1}}
\newcolumntype{R}[1]{>{\PreserveBackslash\raggedleft}p{#1}}
\newcolumntype{L}[1]{>{\PreserveBackslash\raggedright}p{#1}}
\newcolumntype{P}[1]{>{\raggedright\arraybackslash}m{#1}}

\newcommand{\std}[1]{\tiny{$\pm$#1}}

\theoremstyle{plain}

\newtheorem{proposition}{Proposition}
\newtheorem{lemma}{Lemma}

\theoremstyle{definition}
\newtheorem{definition}{Definition}

\theoremstyle{remark}
\newtheorem{remark}{Remark}

\def\BibTeX{{\rm B\kern-.05em{\sc i\kern-.025em b}\kern-.08em
    T\kern-.1667em\lower.7ex\hbox{E}\kern-.125emX}}

\usepackage{eso-pic}
\AddToShipoutPictureBG*{\AtPageLowerLeft{\put(0,22){\parbox{\paperwidth}{\centering\scriptsize\textcopyright~2026 IEEE. Personal use of this material is permitted. Permission from IEEE must be obtained for all other uses, in any current or future media,\\ including reprinting/republishing this material for advertising or promotional purposes, creating new collective works, for resale or redistribution to servers or lists,\\ or reuse of any copyrighted component of this work in other works. Accepted to the 2026 IEEE International Conference on Big Data (BigData).}}}}

\begin{document}

\title{TC-GNN-Flow: Relational Coupling Flows with Calibrated Intervals for Traffic Forecasting}

\author{\IEEEauthorblockN{YongKyung Oh}
\IEEEauthorblockA{\textit{Pusan National University}\\
Republic of Korea \\
yongkyung.oh@pusan.ac.kr}}

\maketitle

\begin{abstract}
Traffic forecasting over sensor networks requires models that represent temporal evolution and multivariate dependence while keeping inference cost manageable. 
Neural ODE-based forecasters provide a continuous-time formulation, but their reliance on iterative numerical solvers can make inference expensive in high-dimensional sensor networks.
Many graph forecasters also depend on predefined road-network topology, which may not capture time-varying, data-driven dependencies.
We propose TC-GNN-Flow, a relational-flow framework for traffic forecasting over sensor networks.
The model combines a temporal-convolution encoder that aggregates learned representation channels through data-derived graphs with a solver-free Coupling Flow temporal module.
For interval estimation, the model uses Flow-CQR, a conformalized quantile-regression calibration of flow-derived latent-sampling quantiles on a validation split.
Experiments on four PeMS traffic benchmarks show competitive point-forecasting accuracy, while parameter-matched temporal-module comparisons indicate lower forward latency than differential-equation-based replacements.
Across the uncertainty evaluations, uncalibrated Flow Latent Sampling gives narrow but under-covered intervals, while Flow-CQR keeps coverage near the 80\% target and attains the lowest interval score among the evaluated interval methods.
\end{abstract}


\section{Introduction}\label{sec:intro}

Traffic forecasting over sensor networks requires models that capture temporal dynamics, sensor interactions, and predictive uncertainty. Existing graph-based approaches model spatiotemporal dependencies through road-network structure, diffusion propagation, adaptive adjacency learning, or temporal convolution~\citep{yu_spatio-temporal_2018,li_diffusion_2018,wu_graph_2019}. 
More recently, attention-based and Ordinary Differential Equation (ODE)-based extensions have further expanded this line of research~\citep{guo_attention_2019,song_spatial-temporal_2020,fang_spatial-temporal_2021,chen_attention_2025}.
In deployment, differential-equation-based temporal modules require repeated solver calls~\citep{chen_neural_2018,bilos_neural_2021}. Prediction intervals also need calibration beyond point forecasting~\citep{salinas_deepar_2020,gal_dropout_2016,lakshminarayanan_simple_2017,vovk_algorithmic_2005}, since in non-recurring regimes point forecasts alone can be misleading~\citep{oh_predicting_2026}.

\begin{figure*}[!t]
\centering\captionsetup{justification=justified, skip=5pt}
\captionsetup[subfigure]{justification=centering, skip=5pt}
\subfloat[Sensor correlation]{%
    \includegraphics[width=0.25\linewidth]{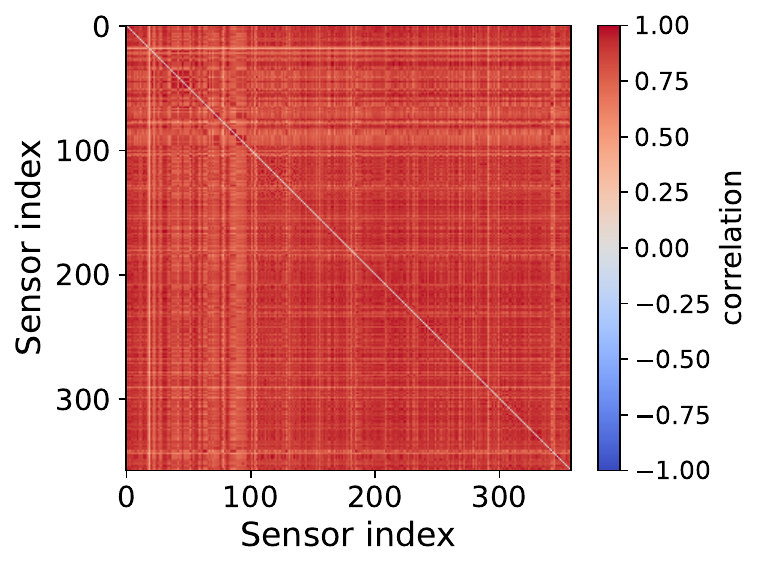}}
\hfill
\subfloat[Traffic-flow trajectories]{%
    \includegraphics[width=0.35\linewidth]{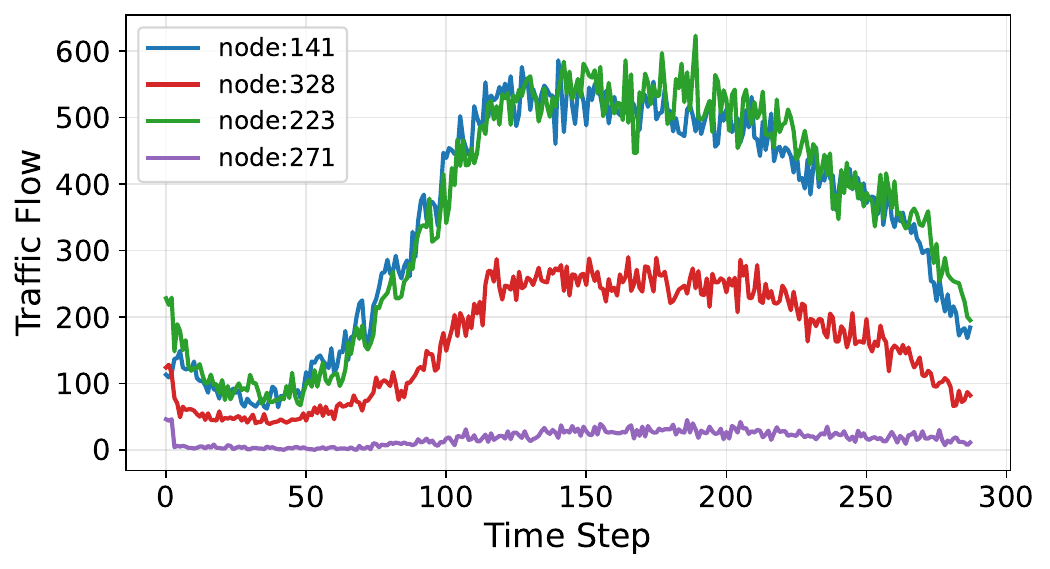}}
\hfill
\subfloat[Sensor-correlation graph]{%
    \includegraphics[width=0.35\linewidth]{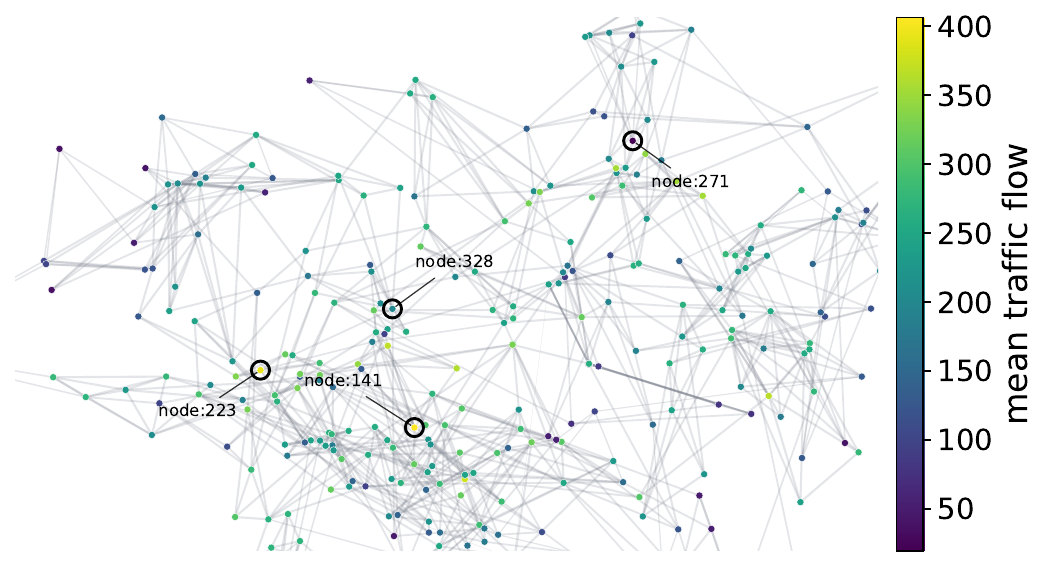}}
\caption{PEMS03 traffic observations. The panels show pairwise sensor correlations, selected-sensor traffic-flow trajectories, and the correlation-based graph among these sensors.}
\label{fig:motivation}
\end{figure*}

These research directions remain largely separate. Graph forecasters that learn relational structure often rely on solver-based temporal modules or report only point estimates, leaving efficient inference and calibrated uncertainty largely unaddressed~\citep{wu_graph_2019,fang_spatial-temporal_2021,salinas_deepar_2020}. This gap motivates a solver-free relational forecaster with calibrated prediction intervals~\citep{romano_conformalized_2019}.

We propose Temporal-Convolution Graph Neural Network Flow (TC-GNN-Flow), a relational flow model for multivariate traffic forecasting that integrates Flow-Conformalized Quantile Regression (Flow-CQR) for uncertainty quantification (UQ).
The TC-GNN encoder couples temporal convolution with relational aggregation among learned representation channels, using their correlations to construct each graph. 
Temporal dynamics are modeled using a solver-free Coupling Flow module~\citep{bilos_neural_2021,dinh_density_2017}, implemented as a fixed stack of affine coupling transformations.
Perturbations of the forward flow state provide predictive samples.
Specifically, Flow-CQR takes latent-sampling quantiles as the base interval and calibrates them on a validation split using conformalized quantile regression~\citep{romano_conformalized_2019}.
 
In this study, we make three contributions.
\begin{itemize}
    \item A graph-based encoder that combines temporal convolution with data-derived dependencies among learned representation channels.
    \item A solver-free flow-based temporal projection whose forward flow state is used to construct latent-sampling quantiles for Flow-CQR intervals.
    \item Empirical evaluation on four PeMS traffic datasets, including point forecasting, latency analysis, and interval evaluation across multiple UQ methods.
\end{itemize}

Section~\ref{sec:related_work} reviews continuous-time neural models, dynamic graph learning, and probabilistic forecasting. Section~\ref{sec:methodology} defines the forecasting problem and the TC-GNN-Flow components. Section~\ref{sec:experiments} reports point forecasting, ablations, uncertainty evaluation, and sensitivity analysis. Section~\ref{sec:discussion} states the runtime scope and limitations. Section~\ref{sec:conclusion} concludes the paper.

\section{Related Work}\label{sec:related_work}

\subsection{Continuous-Time Neural Models}
Neural ODEs~\citep{chen_neural_2018} model latent dynamics as $\frac{\rd \vz}{\rd t} = f_\theta(\vz, t)$ and solve them through numerical integration, providing a continuous depth formulation for sequence modeling.
Extensions to stochastic and controlled settings~\citep{oh_comprehensive_2025} address irregular sampling and distribution shift, while coupled spatial-temporal ODEs~\citep{fang_spatial-temporal_2021,jin_multivariate_2023} model multivariate interactions through joint integration. 
Even when invertible flows learn structured control paths within controlled differential equations~\citep{oh_flowpath_2026}, state integration still requires a solver. Computational cost therefore increases with sequence length and accuracy tolerance.

Neural Flows~\citep{bilos_neural_2021} replace numerical solvers by parameterizing the solution map $F$ with $F(\vz_0, t)=\vz_t$ as an invertible neural network. Among the proposed variants, the Coupling Flow architecture has an analytical inverse and an $O(d)$ Jacobian determinant, which allows module-level density calculation without integration. Neural Flows differ from normalizing flows~\citep{dinh_density_2017,kingma_glow_2018}, which learn static mappings between data and latent distributions for density estimation. Neural Flows instead use time-dependent transformations. We adopt the Coupling Flow architecture for temporal projection using coupling layers originally developed for density estimation~\citep{dinh_density_2017}.

\subsection{Dynamic Graph Learning}
Many continuous-time models assume a known interaction structure, but in many applications the dependency graph is unknown or only partially observed, and can shift under incidents~\citep{lee_quantifying_2023}. Methods such as Neural Relational Inference estimate this structure from data~\citep{kipf_neural_2018}.
Graph neural network methods for traffic forecasting model spatial dependencies from data or predefined road networks. STGCN~\citep{yu_spatio-temporal_2018} combines spectral graph convolution with gated temporal convolution. DCRNN~\citep{li_diffusion_2018} models diffusion processes on directed graphs. Graph WaveNet~\citep{wu_graph_2019} and MTGNN~\citep{wu_connecting_2020} learn adaptive adjacency matrices during training. 
More general formulations use learned message passing. The relational graph network framework~\citep{battaglia_relational_2018} and attention-based operators~\citep{brody_how_2022} extend beyond linear dependence.
Furthermore, ASTGCN~\citep{guo_attention_2019} introduces spatial-temporal attention for dynamic correlations. STSGCN~\citep{song_spatial-temporal_2020} captures localized spatial-temporal dependencies through synchronous modeling.

Recently, STGODE~\citep{fang_spatial-temporal_2021} and ASTMGODE~\citep{chen_attention_2025} incorporate Neural ODE solvers into graph architectures for continuous-time spatial-temporal modeling, at the cost of iterative integration.
These approaches indicate that the choice of graph structure affects traffic forecasting results. 
Our dynamic graph encoder estimates dependencies from feature correlations and therefore does not require a predefined topology.

\subsection{Probabilistic Forecasting}

Most spatio-temporal models are designed for point forecasts and produce deterministic outputs. Probabilistic alternatives include parametric likelihood training~\citep{salinas_deepar_2020}, Monte Carlo dropout~\citep{gal_dropout_2016}, deep ensembles~\citep{lakshminarayanan_simple_2017}, and quantile regression~\citep{gasthaus_probabilistic_2019}. These methods require distributional assumptions, multiple forward passes, or horizon-dependent decoding cost.

We use the flow representation to form base quantile intervals through latent sampling, and then calibrate those intervals with conformalized quantile regression (CQR)~\citep{romano_conformalized_2019}. Unlike split conformal intervals around a point forecast, CQR calibrates lower and upper quantile bounds directly through the nonconformity score $\max(\ell-y,\,y-u)$, allowing the interval width to vary across test windows while retaining finite-sample marginal coverage under exchangeability~\citep{vovk_algorithmic_2005}.
This comparison separates instance-level sharpness from marginal coverage~\citep{gneiting_probabilistic_2007} and follows prior work on recalibration of regressors~\citep{kuleshov_accurate_2018}.
We evaluate Flow-CQR as the calibrated interval method and compare it with MC Dropout, Input Perturbation, Flow Latent Sampling, and Split Conformal using proper scoring rules~\citep{gneiting_strictly_2007}.

\section{Methodology}\label{sec:methodology}

We consider $N$ interacting variables observed over discrete time steps. At time $t$, the observations are $\vx_t \in \sR^{N \times D}$, where $D$ is the feature dimension. Given historical observations $\mX = [\vx_{t-T+1}, \ldots, \vx_t] \in \sR^{N \times T \times D}$ over $T$ steps, the goal is to predict $\hat{\mY} = [\hat{\vx}_{t+1}, \ldots, \hat{\vx}_{t+\tau}] \in \sR^{N \times \tau \times D}$ for forecasting horizon $\tau$. The PeMS evaluation in this paper uses a fixed sensor set and regularly sampled 5-minute observations, following the standard traffic forecasting protocol. At each layer, the model forms data-derived relational matrices from correlations in the learned representation.

Specifically, Figure~\ref{fig:motivation} shows dense PEMS03 sensor correlations, scale-dependent selected-node trajectories, and a correlation-based adjacency among sensors.

\subsection{Overall Architecture of TC-GNN-Flow}

TC-GNN-Flow uses a TC-GNN encoder, a Coupling Flow temporal module, and a linear decoder. The flow module applies fixed-depth invertible transformations instead of differential-equation-based integration. Flow-CQR calibrates latent-sampling quantile intervals. MC Dropout, Input Perturbation, Flow Latent Sampling, and Split Conformal are interval baselines.

The GNN Encoder first embeds the sensor observations into a learned sequence representation and processes it using graph convolutions with temporal convolution. The Coupling Flow module applies invertible transformations for the temporal projection. A linear Decoder maps the residual-normalized flow state to predictions.

\paragraph{TC-GNN Encoder}
The encoder is named TC-GNN (Temporal Convolution GNN) as it integrates temporal convolution into its graph propagation steps. A standard graph layer applies only relational aggregation across representation channels as
\begin{equation}
\mH^{(k+1)} = \sigma\left(\mH^{(k)} \tilde{\mA}^{(k)} + \mH^{(k)} \mW^{(k)}\right)
\label{eq:gcn}
\end{equation}
In contrast, TC-GNN applies temporal convolution before relational aggregation in its intermediate propagation steps as
\begin{equation}
\begin{aligned}
\mH^{(k+1)} &= \sigma\left(\mC^{(k)} \tilde{\mA}^{(k)} + \mC^{(k)} \mW^{(k)}\right),\\
\mC^{(k)} &= \text{Conv1d}(\mH^{(k)})
\end{aligned}
\label{eq:tcgnn}
\end{equation}
where $\mH^{(k)} \in \sR^{(T+\tau) \times d}$ denotes the learned sequence representation at propagation step $k$ for a batch item after temporal projection, $\text{Conv1d}(\cdot)$ applies temporal convolution with kernel size $K$, $\tilde{\mA}^{(k)} \in \sR^{d \times d}$ is the normalized relational matrix among the $d$ representation channels, recomputed from $\mH^{(k)}$ at each step, $\mW^{(k)} \in \sR^{d \times d}$ is a learnable weight matrix, and $\sigma$ is ReLU. This couples temporal filtering and relational aggregation inside each step. The index $k$ counts propagation steps inside an encoder block, and $l$ in Algorithm~\ref{alg:forward} counts encoder and flow blocks.

\paragraph{Dynamic Adjacency}
We compute the adjacency from feature correlations as
\begin{equation}
\mA^{(k)}_{ij} = \mathbb{I}\!\left[\,\bigl|\text{corr}(\mH^{(k)})_{ij}\bigr| > \gamma\,\right],
\label{eq:adj}
\end{equation}
where $\text{corr}(\cdot)$ computes pairwise Pearson correlations between learned representation channels across the temporal dimension, $\mathbb{I}[\cdot]$ is the indicator function, and $\gamma$ is a fixed correlation threshold (set to $0.1$). Taking the absolute value keeps both strongly positive and strongly negative correlations as edges. We then add self-loops and apply the symmetric normalization $\tilde{\mA}^{(k)}=(\mD^{(k)})^{-1/2}(\mA^{(k)}+\mI)(\mD^{(k)})^{-1/2}$, where $\mD^{(k)}$ is the degree matrix of $\mA^{(k)}+\mI$, before aggregation.
Each node of this graph is a learned channel that combines information from all sensors, so its edges describe dependence in the embedded representation.

This is a \emph{hard} (binary) graph construction, where each pair of learned representation channels is either connected or not. A \emph{soft} alternative instead retains continuous, normalized edge weights, for example $\softmax(\mathrm{ReLU}(\cdot))$ in adaptive-adjacency methods~\citep{wu_graph_2019} or learned attention weights~\citep{velickovic_graph_2018,brody_how_2022}. Such soft weighting gives differentiable, weighted aggregation at the cost of sparsity and interpretability. We adopt the hard, parameter-free thresholding, which is consistent with the symmetric GCN normalization used here and keeps the graph step free of learnable parameters. More expressive soft or learned relational blocks are discussed in Section~\ref{sec:conclusion}.

\paragraph{Flow-based Projection}
To model temporal dynamics, we use Coupling Flow \citep{bilos_neural_2021,dinh_density_2017}. Unlike Neural ODEs that require numerical integration, Coupling Flow directly parameterizes invertible transformations.

\begin{definition}[Coupling Layer]
Given input $\vz = [\vz_a, \vz_b]$ split along the feature dimension,
\begin{align}
\vz'_a = \vz_a, \quad
\vz'_b = \vz_b \odot \exp(s(\vz_a)) + t(\vz_a),
\label{eq:coupling}
\end{align}
where $s(\cdot)$ and $t(\cdot)$ are MLPs for scale and translation.
\end{definition}

The inverse mapping is
\begin{align}
\vz_a &= \vz'_a, \quad \vz_b = (\vz'_b - t(\vz'_a)) \odot \exp(-s(\vz'_a))
\label{eq:coupling_inv}
\end{align}

\begin{lemma}[Coupling-module invertibility]\label{lem:invertibility}
For continuously differentiable maps $s$ and $t$ from $\sR^{d/2}$ to $\sR^{d/2}$, the affine coupling layer of Eq.~\eqref{eq:coupling} is a diffeomorphism with closed-form inverse Eq.~\eqref{eq:coupling_inv} and log-determinant $\log|\det \mJ| = \sum_i s_i(\vz_a)$. Stacking $M$ layers preserves both properties.
\end{lemma}

At inference, the model perturbs the forward flow state to draw latent samples, and Flow-CQR calibrates the resulting quantile intervals.

Then, the embedded sequence representation is temporally projected to cover the input and forecast horizon and passed through the temporal blocks to produce $\mH^{(L)}$.
The linear decoder then projects this final representation to the output variables.
\begin{equation}
\hat{\mY} = \mathrm{Linear}\!\left(\mH^{(L)}\right)_{t+1:t+\tau}
\label{eq:decoder}
\end{equation}
where $\mathrm{Linear}(\cdot)$ denotes the shared output projection and the subscript selects the forecast horizon.
Algorithm~\ref{alg:forward} summarizes the forward pass.
Here, $\mR^{(l)}$ is the relational encoder output, computed by applying Eqs.~\eqref{eq:tcgnn} and~\eqref{eq:adj} at each propagation step, and $\mathrm{Proj}_{T\rightarrow T+\tau}$ is the learned temporal projection. $\mathrm{FlowBlock}$ denotes the temporal block with its residual connection and layer normalization, and $\mH^{(l)}$ is its normalized output.

\begin{algorithm}[htb]
\footnotesize
\caption{Forward Pass of TC-GNN-Flow}
\label{alg:forward}
\begin{algorithmic}[1]
\REQUIRE Historical observations $\mX$
\ENSURE Predictions $\hat{\mY} \in \sR^{N \times \tau \times D}$
\STATE $\bar{\mX},\mS_{\mX} \leftarrow \mathrm{MeanStd}(\mX)$
\STATE $\mX_{\mathrm{norm}} \leftarrow (\mX-\bar{\mX})/\mS_{\mX}$
\STATE $\mH^{(0)} \leftarrow \mathrm{Embed}(\mX_{\mathrm{norm}})$
\STATE $\mH^{(0)} \leftarrow \mathrm{Proj}_{T\rightarrow T+\tau}(\mH^{(0)})$
\FOR{$l = 1, \ldots, L$}
  \STATE $\mR^{(l)} \leftarrow \mathrm{EncoderBlock}^{(l)}(\mH^{(l-1)})$
  \STATE $\mH^{(l)} \leftarrow \mathrm{FlowBlock}^{(l)}(\mR^{(l)})$
\ENDFOR
\STATE $\tilde{\mY} \leftarrow \mathrm{Linear}(\mH^{(L)})$
\STATE $\hat{\mY} \leftarrow \mS_{\mX}\odot \tilde{\mY}_{t+1:t+\tau}+\bar{\mX}$
\RETURN $\hat{\mY}$
\end{algorithmic}
\end{algorithm}

\subsection{Calibrated Uncertainty via Flow-CQR}\label{sec:flowcqr}
Flow-CQR starts from the flow latent-sampling quantile interval and conformalizes the interval on the validation split without treating the flow as a likelihood model. For each scalar output coordinate $s$, let $[\ell_{i,s},u_{i,s}]$ denote the latent-sampling lower and upper quantiles for calibration example $i$. CQR computes
\begin{equation}
e_{i,s}=\max\{\ell_{i,s}-y_{i,s},\,y_{i,s}-u_{i,s}\},
\label{eq:cqr_score_main}
\end{equation}
takes the finite-sample corrected conformal quantile $\hat e_\alpha^{(s)}$ of these scores, and returns the test interval
\begin{equation}
[L_{t,s},U_{t,s}]=[\ell_{t,s}^{\mathrm{test}}-\hat e_\alpha^{(s)},\,u_{t,s}^{\mathrm{test}}+\hat e_\alpha^{(s)}].
\label{eq:cqr_interval_main}
\end{equation}
This calibrates the latent quantile interval itself. The width can therefore remain window-dependent instead of becoming a constant-width band around the mean (Algorithm~\ref{alg:cqr}). Appendix~\ref{app:algorithm} also defines MC Dropout, Input Perturbation, Flow Latent Sampling, and Split Conformal as interval baselines.

\begin{proposition}[Coordinate-wise conformal marginal coverage]\label{prop:conformal}
Fix a scalar output coordinate $s$ and condition on the trained model. Let the calibration scores $a^{(s)}_1,\dots,a^{(s)}_{n_s}$ be exchangeable with the test score, with $a^{(s)}=|y^{(s)}-\hat y^{(s)}|$ for Split Conformal and $a^{(s)}=\max\{\ell-y,\,y-u\}$ for Flow-CQR, and let $\hat q^{(s)}_\alpha$ be the $\lceil(n_s+1)(1-\alpha)\rceil$-th smallest calibration score for $\alpha \geq 1/(n_s+1)$. Then $\mathcal{C}^{(s)}_\alpha(x)=\{y \mid a^{(s)}(x,y)\leq \hat{q}^{(s)}_\alpha\}$ satisfies
\begin{equation}
\mathbb{P}\!\left(y^{(s)} \in \mathcal{C}^{(s)}_\alpha(x)\right) \geq 1-\alpha.
\end{equation}
The residual score recovers the mean-centered interval $[\hat{y}^{(s)}-\hat q_\alpha^{(s)},\hat{y}^{(s)}+\hat q_\alpha^{(s)}]$, and the CQR score recovers Eq.~\eqref{eq:cqr_interval_main}.
\end{proposition}

Under exchangeability, the corrected calibration quantile bounds the test-score exceedance probability by $\alpha$. The non-strict score inequality retains ties, preserving the coverage lower bound~\citep{vovk_algorithmic_2005,lei_distribution-free_2018}.

\begin{remark}[Scope of the conformal guarantee]\label{rem:conformal_scope}
The guarantee is marginal for a fixed scalar coordinate and requires calibration scores exchangeable with the test score given the trained model. The experiments use chronological splits, and the validation split also determines early stopping, so Table~\ref{tab:uq-all-datasets} reports empirical coverage~\citep{oliveira_split_2024,barber_conformal_2023}.
\end{remark}

For a fixed output coordinate $s$, the per-window latent quantiles $\ell_{t,s}^{\mathrm{test}},u_{t,s}^{\mathrm{test}}$ (Algorithm~\ref{alg:uq}) vary with the test window $t$, so Flow-CQR yields a window-dependent width $U_{t,s}-L_{t,s}=(u_{t,s}^{\mathrm{test}}-\ell_{t,s}^{\mathrm{test}})+2\hat e_\alpha^{(s)}$, whereas Split Conformal gives the constant width $2\hat q_\alpha^{(s)}$. Flow-CQR retains the latent window-dependent width up to a coordinate-wise offset $2\hat e_\alpha^{(s)}$ (constant in $t$, possibly negative under calibration over-coverage). Table~\ref{tab:uq-all-datasets} shows a lower interval score for Flow-CQR than for Split Conformal at comparable empirical coverage.

\subsection{Coupling Flow Properties}
The architecture separates relational encoding, temporal projection, and interval calibration. This design is useful for multivariate traffic forecasting because sensor interactions must be inferred from data, while temporal modeling should maintain predictable inference cost. In contrast to ODE-based temporal modules that require numerical integration and solver-dependent function evaluations~\citep{chen_neural_2018,fang_spatial-temporal_2021}, the Coupling Flow projection adopts the coupling architecture of Neural Flows as a fixed stack of affine coupling transformations~\citep{bilos_neural_2021,dinh_density_2017}.
\begin{enumerate}
\item \textbf{Invertibility.} The Coupling Flow module is invertible (Lemma~\ref{lem:invertibility}). The resulting flow state is used to form latent-sampling quantiles for Flow-CQR intervals.
\item \textbf{Solver-free temporal projection.} \Eqref{eq:coupling} is computed by a fixed stack of coupling transformations, so this module does not require iterative integration.
\item \textbf{Closed-form log-determinant.} $\det \mJ = \prod_i \exp(s_i(\vz_a))$, computable in $O(d)$ time.
\end{enumerate}

The same encoder, temporal module, and decoder support both point forecasting and interval construction.

\section{Experiments}\label{sec:experiments}

\subsection{Traffic Forecasting Benchmark}\label{sec:traffic_benchmark}
We evaluate four traffic flow datasets from the California Department of Transportation Performance
Measurement System (Caltrans PeMS) \citep{chen_freeway_2001}. These datasets, following the benchmark
protocol of \citet{guo_attention_2019} and \citet{song_spatial-temporal_2020}, are widely used benchmarks for traffic forecasting.
The implementation builds on TSLib\footnote{\url{https://github.com/thuml/Time-Series-Library}}, and our source code is available online\footnote{\url{https://github.com/yongkyung-oh/TC-GNN-Flow}}.
\begin{table}[htb]
\scriptsize\centering\captionsetup{skip=5pt}
\caption{PeMS dataset statistics. Edge counts describe the provided road networks.}
\label{tab:datasets}
\begin{tabular}{lcccc}
\toprule
Dataset & Time steps & Time range & Sensors & Road edges \\
\midrule
\textsc{PEMS03} & 26,208 & 09/2018 to 11/2018 & 358 & 547 \\
\textsc{PEMS04} & 16,992 & 01/2018 to 02/2018 & 307 & 340 \\
\textsc{PEMS07} & 28,224 & 05/2017 to 08/2017 & 883 & 866 \\
\textsc{PEMS08} & 17,856 & 07/2016 to 08/2016 & 170 & 295 \\
\bottomrule
\end{tabular}
\end{table}

\begin{table*}[!t]
\begin{minipage}[t]{0.49\textwidth}
\begingroup
\scriptsize\centering\captionsetup{skip=5pt}
\caption{Performance comparison on \textsc{PEMS03} / \textsc{PEMS04} 
(\textbf{Best} and \underline{second-best} results are indicated.)
}\label{tab:benchmark1}
\begin{tabular}{@{}l*{6}{C{0.7cm}}@{}}
\toprule
\multirow{2}{*}{\textbf{Method}} & \multicolumn{3}{c}{\textsc{PEMS03}}                                  & \multicolumn{3}{c}{\textsc{PEMS04}}                                  \\ \cmidrule(lr){2-4} \cmidrule(lr){5-7}
& {MAE}         & {RMSE}        & {MAPE}          & {MAE}         & {RMSE}        & {MAPE}          \\ \midrule
SVR                & 23.67                & 36.32                & 23.09\%                & 29.68                & 45.89                & 20.31\%                \\
LSTM               & 21.87                & 35.43                & 21.46\%                & 27.46                & 41.91                & 17.94\%                \\
TCN                & 19.99                & 33.11                & 21.19\%                & 26.85                & 39.44                & 18.12\%                \\
DCRNN              & 18.23                & 30.47                & 18.92\%                & 26.74                & 38.38                & 17.48\%                \\
STGCN              & 17.46                & 30.42                & 17.42\%                & 22.76                & 35.41                & 14.54\%                \\
ASTGCN(r)          & 17.43                & 29.54                & 17.36\%                & 23.02                & 35.87                & 17.37\%                \\
Graph WaveNet       & 19.34                & 32.87                & 19.02\%                & 25.11                & 40.05                & 17.32\%                \\
STSGCN             & 17.92                & 28.51                & 16.81\%                & 21.31                & 34.88                & 15.38\%                \\
STGODE             & 16.64                & 27.19                & 18.63\%                & 21.08                & 32.84                & 15.33\%                \\
PGECRN             & 16.25                & 26.28                & 17.25\%                & 21.58                & 32.69                & {\ul 14.45\%}          \\
PatchTST           & 16.84                & 26.35                & 19.13\%                & 22.06                & 34.38                & 15.71\%                \\
ASTMGODE           & {\ul 15.86}          & {\ul 24.27}          & {\ul 16.68\%}          & {\ul 20.84}          & {\textbf{30.57}}     & 14.97\%                \\
\midrule
\textbf{TC-GNN-Flow} & {\textbf{14.39}} & {\textbf{22.99}} & {\textbf{14.70\%}} & {\textbf{19.72}} & {\ul 31.82}          & {\textbf{12.86\%}} \\ \bottomrule
\end{tabular}
\endgroup

\end{minipage}\hfill
\begin{minipage}[t]{0.49\textwidth}
\begingroup
\scriptsize\centering\captionsetup{skip=5pt}
\caption{Performance comparison on \textsc{PEMS07} / \textsc{PEMS08} \\
(\textbf{Best} and \underline{second-best} results are indicated.)}
\label{tab:benchmark2}
\begin{tabular}{@{}l*{6}{C{0.7cm}}@{}}
\toprule
\multirow{2}{*}{\textbf{Method}} & \multicolumn{3}{c}{\textsc{PEMS07}}                                  & \multicolumn{3}{c}{\textsc{PEMS08}}                                  \\ \cmidrule(lr){2-4} \cmidrule(lr){5-7}
& {MAE}         & {RMSE}        & {MAPE}          & {MAE}         & {RMSE}        & {MAPE}          \\ \midrule
SVR                & 34.07                & 51.62                & 16.94\%                & 24.32                & 37.71                & 15.73\%                \\
LSTM               & 30.18                & 45.25                & 13.31\%                & 22.36                & 34.61                & 14.33\%                \\
TCN                & 28.85                & 42.51                & 13.18\%                & 19.01                & 28.64                & 12.49\%                \\
DCRNN              & 25.76                & 38.86                & 11.69\%                & 17.85                & 27.83                & 11.45\%                \\
STGCN              & 25.36                & 39.17                & 11.15\%                & 18.05                & 27.82                & 11.44\%                \\
ASTGCN(r)          & 26.57                & 41.67                & 12.03\%                & 18.39                & 29.08                & 12.36\%                \\
Graph WaveNet       & 26.41                & 41.62                & 12.07\%                & 17.71                & 27.01                & 11.47\%                \\
STSGCN             & 24.54                & 38.92                & 10.41\%                & 17.22                & 27.25                & 11.84\%                \\
STGODE             & 23.75                & 37.25                & 10.61\%                & 16.92                & 25.98                & 10.91\%                \\
PGECRN             & 23.39                & {\ul 36.32}          & 10.99\%                & 16.71                & 25.78                & 10.99\%                \\
PatchTST           & 25.06                & 39.58                & 11.02\%                & 16.72                & 26.45                & 11.49\%                \\
ASTMGODE           & {\ul 22.73}          & {\textbf{34.34}}     & {\ul 10.33\%}          & {\ul 16.38}          & {\textbf{24.25}}     & {\ul 10.83\%}          \\
\midrule
\textbf{TC-GNN-Flow} & {\textbf{22.30}} & 36.45 & {\textbf{9.50\%}} & {\textbf{15.79}} & {\ul 24.43}          & {\textbf{9.92\%}} \\ \bottomrule
\end{tabular}
\endgroup

\end{minipage}
\end{table*}

\begin{table*}[!t]
\begin{minipage}[t]{0.49\textwidth}
\begingroup
\scriptsize\centering\captionsetup{skip=5pt}
\caption{Ablation study on \textsc{PEMS03} / \textsc{PEMS04} \\
(Mean $\pm$ standard deviation across five independent runs.)
}
\label{tab:ablation1}
\begin{tabular}{@{}l*{6}{C{0.8cm}}@{}}
\toprule
\multirow{2}{*}{\textbf{Method}} &
\multicolumn{3}{c}{\textsc{PEMS03}} &
\multicolumn{3}{c}{\textsc{PEMS04}} \\
\cmidrule(lr){2-4}\cmidrule(l){5-7}
& {MAE} & {RMSE} & {MAPE}
& {MAE} & {RMSE} & {MAPE} \\
\midrule
\textbf{TC+C} & 14.39 \std{0.07} & 22.99 \std{0.10} & 14.70 \std{0.10} & 19.72 \std{0.05} & 31.82 \std{0.06} & 12.86 \std{0.06} \\
\midrule
TC+G & 14.47 \std{0.11} & 23.10 \std{0.16} & 14.65 \std{0.14} & 19.84 \std{0.04} & 31.99 \std{0.07} & 12.98 \std{0.14} \\
TC+R & 14.46 \std{0.08} & 23.05 \std{0.12} & 14.71 \std{0.13} & 19.78 \std{0.03} & 31.92 \std{0.05} & 12.90 \std{0.08} \\
TC+L & 14.70 \std{0.31} & 23.45 \std{0.48} & 15.00 \std{0.33} & 19.96 \std{0.07} & 32.13 \std{0.12} & 13.05 \std{0.09} \\
\midrule
GNN+C & 14.58 \std{0.05} & 23.32 \std{0.11} & 14.83 \std{0.05} & 19.89 \std{0.06} & 32.11 \std{0.11} & 13.00 \std{0.08} \\
GNN+G & 14.56 \std{0.06} & 23.26 \std{0.05} & 14.87 \std{0.13} & 19.92 \std{0.11} & 32.12 \std{0.20} & 13.03 \std{0.10} \\
GNN+R & 14.59 \std{0.11} & 23.34 \std{0.19} & 14.81 \std{0.09} & 19.95 \std{0.14} & 32.15 \std{0.21} & 13.05 \std{0.09} \\
GNN+L & 14.61 \std{0.07} & 23.32 \std{0.13} & 14.86 \std{0.12} & 20.01 \std{0.09} & 32.24 \std{0.12} & 13.10 \std{0.08} \\
\midrule
C only & 14.68 \std{0.04} & 23.51 \std{0.09} & 14.92 \std{0.11} & 19.74 \std{0.04} & 31.95 \std{0.09} & 12.90 \std{0.06} \\
G only & 14.54 \std{0.05} & 23.26 \std{0.12} & 14.79 \std{0.10} & 19.96 \std{0.08} & 32.17 \std{0.11} & 13.08 \std{0.07} \\
R only & 14.78 \std{0.05} & 23.70 \std{0.08} & 14.99 \std{0.16} & 19.75 \std{0.07} & 31.93 \std{0.09} & 12.93 \std{0.06} \\
\bottomrule
\end{tabular}
\endgroup

\end{minipage}\hfill
\begin{minipage}[t]{0.49\textwidth}
\begingroup
\scriptsize\centering\captionsetup{skip=5pt}
\caption{Ablation study on \textsc{PEMS07} / \textsc{PEMS08} 
(Mean $\pm$ standard deviation across five independent runs.)
}
\label{tab:ablation2}
\begin{tabular}{@{}l*{6}{C{0.8cm}}@{}}
\toprule
\multirow{2}{*}{\textbf{Method}} &
\multicolumn{3}{c}{\textsc{PEMS07}} &
\multicolumn{3}{c}{\textsc{PEMS08}} \\
\cmidrule(lr){2-4}\cmidrule(l){5-7}
& {MAE} & {RMSE} & {MAPE}
& {MAE} & {RMSE} & {MAPE} \\
\midrule
\textbf{TC+C} & 22.30 \std{0.08} & 36.45 \std{0.09} & 9.50 \std{0.06} & 15.79 \std{0.08} & 24.43 \std{0.09} & 9.92 \std{0.08} \\
\midrule
TC+G & 22.39 \std{0.11} & 36.59 \std{0.19} & 9.54 \std{0.07} & 15.82 \std{0.05} & 24.44 \std{0.07} & 9.93 \std{0.06} \\
TC+R & 22.31 \std{0.03} & 36.53 \std{0.06} & 9.51 \std{0.05} & 15.84 \std{0.09} & 24.54 \std{0.18} & 9.97 \std{0.10} \\
TC+L & 22.95 \std{0.08} & 37.37 \std{0.17} & 9.89 \std{0.09} & 15.88 \std{0.04} & 24.59 \std{0.03} & 9.94 \std{0.03} \\
\midrule
GNN+C & 22.42 \std{0.18} & 36.73 \std{0.26} & 9.54 \std{0.09} & 16.07 \std{0.17} & 24.83 \std{0.33} & 10.13 \std{0.11} \\
GNN+G & 22.45 \std{0.08} & 36.72 \std{0.15} & 9.55 \std{0.07} & 15.94 \std{0.10} & 24.65 \std{0.12} & 10.01 \std{0.10} \\
GNN+R & 22.28 \std{0.02} & 36.48 \std{0.03} & 9.49 \std{0.07} & 15.98 \std{0.08} & 24.71 \std{0.10} & 10.01 \std{0.06} \\
GNN+L & 22.69 \std{0.11} & 37.05 \std{0.22} & 9.65 \std{0.04} & 16.14 \std{0.14} & 24.92 \std{0.20} & 10.14 \std{0.06} \\
\midrule
C only & 22.24 \std{0.05} & 36.55 \std{0.08} & 9.44 \std{0.05} & 16.22 \std{0.17} & 25.12 \std{0.31} & 10.18 \std{0.11} \\
G only & 22.59 \std{0.18} & 36.92 \std{0.26} & 9.61 \std{0.11} & 16.07 \std{0.11} & 24.77 \std{0.18} & 10.11 \std{0.04} \\
R only & 22.31 \std{0.07} & 36.64 \std{0.12} & 9.44 \std{0.07} & 16.28 \std{0.07} & 25.19 \std{0.12} & 10.30 \std{0.08} \\
\bottomrule
\end{tabular}
\endgroup

\end{minipage}
\end{table*}

All data are aggregated at 5-minute intervals, yielding 288 time steps per day. Traffic flow serves as the prediction target. Following prior work, each dataset is split chronologically into training, validation, and test sets using a 6:2:2 ratio, as in the previous studies.
Given 12 historical time steps, corresponding to 1 hour, we predict traffic flow for the next 12 time steps (60 minutes). Test windows advance by 12 steps, so their forecast horizons do not overlap.
We report the standard point-forecasting metrics used in PeMS traffic benchmarks, namely Mean Absolute Error (MAE), Root Mean Squared Error (RMSE), and Mean Absolute Percentage Error (MAPE), where lower values are better~\citep{guo_attention_2019,song_spatial-temporal_2020,chen_attention_2025}.

For TC-GNN-Flow, we selected the configuration through a grid search over embedding and feed-forward dimensions in $\{32,64,128\}$, while fixing the encoder depth to two layers. The final model uses hidden dimension 128, feed-forward dimension 32, temporal kernel size $K=3$, and a Coupling Flow module with $M=3$ coupling layers. 
We train the model for 50 epochs using Adam with learning rate 0.001 and batch size 32, with early stopping based on validation loss.

\paragraph{Benchmark Comparison}
Tables~\ref{tab:benchmark1} and~\ref{tab:benchmark2} compare TC-GNN-Flow with baseline methods, including PGECRN~\citep{han_principal_2023} and PatchTST~\citep{nie_time_2023}, across four PeMS datasets. Baseline results on these four datasets with 12-step input/output horizons and MAE, RMSE, and MAPE metrics are taken from \citet{chen_attention_2025}. TC-GNN-Flow reports the lowest MAE and MAPE among the listed methods across all four datasets. We report results per dataset and per metric rather than as an aggregate ranking, since a lower mean error alone does not establish consistent superiority~\citep{oh_position_2026-3}.

Solver-based or graph-based baselines achieve lower RMSE on PEMS04, PEMS07, and PEMS08. STGODE~\citep{fang_spatial-temporal_2021} and ASTMGODE~\citep{chen_attention_2025} use Neural ODE solvers. TC-GNN-Flow achieves lower or comparable MAE/MAPE while using a solver-free Coupling Flow temporal module.

\paragraph{Ablation Study}
Tables~\ref{tab:ablation1} and~\ref{tab:ablation2} report ablations over five independent runs. They compare flow variants, flow versus linear projection, and TC-GNN versus a standard GNN. 
For brevity, TC denotes TC-GNN. The projection modules include Coupling Flow (C), GRU Flow (G), ResNet Flow (R), and Linear projection (L), where L removes the flow module and keeps only the shared linear temporal projection. The rows C only, G only, and R only use the corresponding flow module without a graph encoder.

With the TC-GNN encoder fixed, Coupling Flow (TC+C) yields lower mean MAE, RMSE, and MAPE than linear projection (TC+L) on all four datasets. TC+C also has lower mean errors than GNN+C across all four datasets. Compared with Coupling Flow alone, adding TC-GNN lowers all three mean errors on PEMS03, PEMS04, and PEMS08. On PEMS07, TC+C lowers RMSE from 36.55 to 36.45, while C only has lower MAE (22.24 versus 22.30) and MAPE (9.44 versus 9.50).

\subsection{Uncertainty Quantification}\label{sec:uq}

Flow-CQR (Algorithm~\ref{alg:cqr}) is the primary uncertainty method, with its construction in Section~\ref{sec:flowcqr} and the scope of its guarantee in Remark~\ref{rem:conformal_scope}. It conformalizes the latent-sampling quantiles rather than wrapping only the flow mean forecast. 

\begin{table*}[!htb]
\scriptsize\centering\captionsetup{skip=5pt}
\caption{Uncertainty evaluation across four PeMS datasets. Values report mean and standard deviation over five sampling seeds, using one trained checkpoint per dataset.}
\label{tab:uq-all-datasets}
\begin{tabular}{@{}ll*{5}{C{2.5cm}}@{}}
\toprule
Dataset & Metric & MC Dropout & Input Perturbation & Flow Latent Sampling & Split Conformal & Flow-CQR \\
\midrule
\multirow{5}{*}{\textsc{PEMS03}} & Coverage 80\% & 0.117 \std{0.000} & 0.875 \std{0.001} & 0.168 \std{0.000} & \textbf{0.807 \std{0.000}} & \underline{0.808 \std{0.000}} \\
 & Sharpness 80\% $\downarrow$ & \textbf{5.725 \std{0.014}} & 106.734 \std{0.475} & \underline{8.009 \std{0.010}} & 51.280 \std{0.010} & 50.558 \std{0.022} \\
 & Interval Score 80\% $\downarrow$ & 140.183 \std{0.029} & 127.355 \std{0.268} & 133.573 \std{0.032} & \underline{85.002 \std{0.018}} & \textbf{82.695 \std{0.017}} \\
 & Pinball Loss $\downarrow$ & 7.009 \std{0.001} & 6.368 \std{0.013} & 6.679 \std{0.002} & \underline{4.250 \std{0.001}} & \textbf{4.135 \std{0.001}} \\
 & CRPS $\downarrow$ & 14.882 \std{0.003} & 18.557 \std{0.052} & 14.542 \std{0.003} & \underline{12.184 \std{0.003}} & \textbf{12.049 \std{0.002}} \\
\midrule
\multirow{5}{*}{\textsc{PEMS04}} & Coverage 80\% & 0.123 \std{0.000} & 0.870 \std{0.001} & 0.158 \std{0.000} & \underline{0.802 \std{0.000}} & \textbf{0.801 \std{0.000}} \\
 & Sharpness 80\% $\downarrow$ & \textbf{7.172 \std{0.006}} & 148.820 \std{0.151} & \underline{8.872 \std{0.005}} & 69.035 \std{0.021} & 67.524 \std{0.024} \\
 & Interval Score 80\% $\downarrow$ & 185.414 \std{0.043} & 180.935 \std{0.349} & 180.788 \std{0.038} & \underline{113.075 \std{0.024}} & \textbf{110.573 \std{0.019}} \\
 & Pinball Loss $\downarrow$ & 9.271 \std{0.002} & 9.047 \std{0.017} & 9.039 \std{0.002} & \underline{5.654 \std{0.001}} & \textbf{5.529 \std{0.001}} \\
 & CRPS $\downarrow$ & 19.620 \std{0.004} & 26.358 \std{0.099} & 19.408 \std{0.003} & \underline{16.152 \std{0.002}} & \textbf{15.992 \std{0.002}} \\
\midrule
\multirow{5}{*}{\textsc{PEMS07}} & Coverage 80\% & 0.134 \std{0.000} & 0.861 \std{0.001} & 0.174 \std{0.000} & \underline{0.790 \std{0.000}} & \textbf{0.791 \std{0.000}} \\
 & Sharpness 80\% $\downarrow$ & \textbf{8.481 \std{0.010}} & 200.287 \std{0.205} & \underline{11.310 \std{0.006}} & 72.159 \std{0.006} & 71.420 \std{0.030} \\
 & Interval Score 80\% $\downarrow$ & 207.240 \std{0.028} & 241.351 \std{0.584} & 200.067 \std{0.039} & \underline{125.882 \std{0.012}} & \textbf{122.406 \std{0.013}} \\
 & Pinball Loss $\downarrow$ & 10.362 \std{0.001} & 12.068 \std{0.029} & 10.003 \std{0.002} & \underline{6.294 \std{0.001}} & \textbf{6.120 \std{0.001}} \\
 & CRPS $\downarrow$ & 22.002 \std{0.003} & 37.426 \std{0.061} & 21.681 \std{0.003} & \underline{18.039 \std{0.001}} & \textbf{17.842 \std{0.002}} \\
\midrule
\multirow{5}{*}{\textsc{PEMS08}} & Coverage 80\% & 0.119 \std{0.000} & 0.850 \std{0.001} & 0.134 \std{0.001} & \underline{0.804 \std{0.000}} & \textbf{0.803 \std{0.000}} \\
 & Sharpness 80\% $\downarrow$ & \textbf{6.005 \std{0.008}} & 129.261 \std{0.711} & \underline{6.678 \std{0.014}} & 54.048 \std{0.018} & 53.403 \std{0.024} \\
 & Interval Score 80\% $\downarrow$ & 151.059 \std{0.053} & 159.437 \std{0.582} & 149.285 \std{0.021} & \underline{90.431 \std{0.017}} & \textbf{88.428 \std{0.025}} \\
 & Pinball Loss $\downarrow$ & 7.553 \std{0.003} & 7.972 \std{0.029} & 7.464 \std{0.001} & \underline{4.521 \std{0.001}} & \textbf{4.421 \std{0.001}} \\
 & CRPS $\downarrow$ & 16.010 \std{0.003} & 24.255 \std{0.162} & 15.933 \std{0.001} & \underline{13.003 \std{0.002}} & \textbf{12.891 \std{0.003}} \\
\bottomrule
\end{tabular}
\end{table*}

Table~\ref{tab:uq-all-datasets} compares five interval constructions using the same forecasting backbone, as detailed in Appendix~\ref{app:algorithm}. Split Conformal and Flow-CQR use the validation split as the calibration set. For each dataset, we evaluate one trained checkpoint over five independent sampling seeds, using 20 predictive samples per window. MC Dropout uses dropout probability $p=0.1$, while Input Perturbation and Flow Latent Sampling use noise scale 1.0. In the table, bold marks the best entry and underlining marks the second-best entry within each metric row.

\begin{figure}[!htb]
\centering\captionsetup{justification=justified, skip=5pt}
\captionsetup[subfigure]{justification=centering, skip=5pt}
    \subfloat[Point forecast]{
    \includegraphics[width=0.95\linewidth]{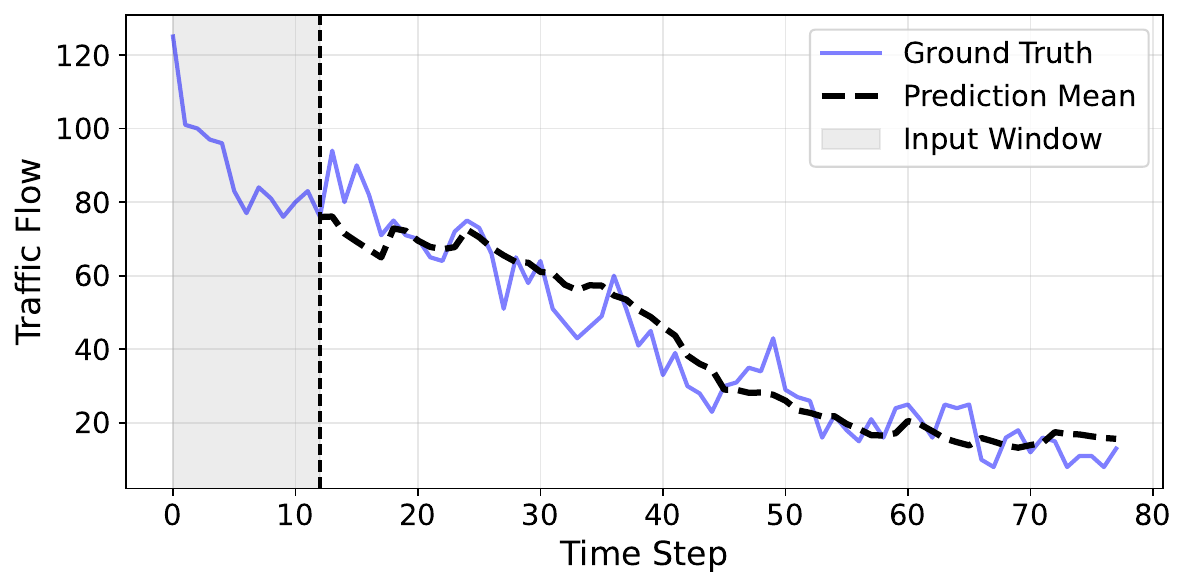}
    } 
    \\
    \subfloat[Flow-CQR interval]{
    \includegraphics[width=0.95\linewidth]{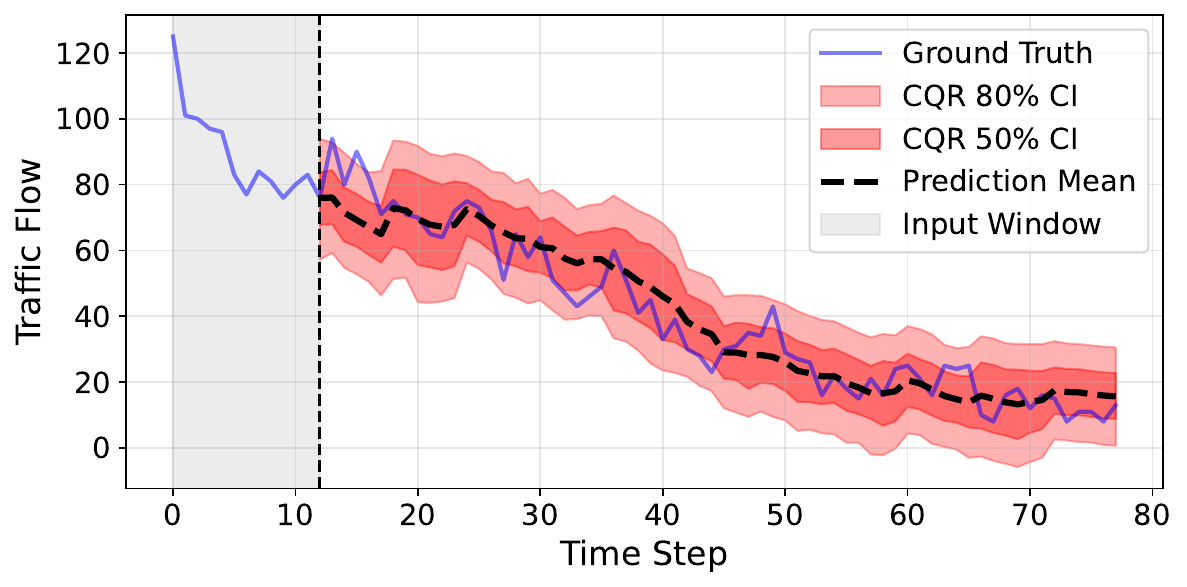}
    } 
\caption{Point forecast and calibrated Flow-CQR intervals on PEMS03 data. (a) Point forecast. (b) Flow-CQR calibrates latent-sampling quantiles with validation-set CQR scores. Shaded bands show the 80\% and 50\% prediction intervals.}
\label{fig:uncertainty}
\end{figure}

\begin{figure*}[!htbp]
\centering\captionsetup{justification=justified, skip=5pt}
    \includegraphics[width=0.95\linewidth]{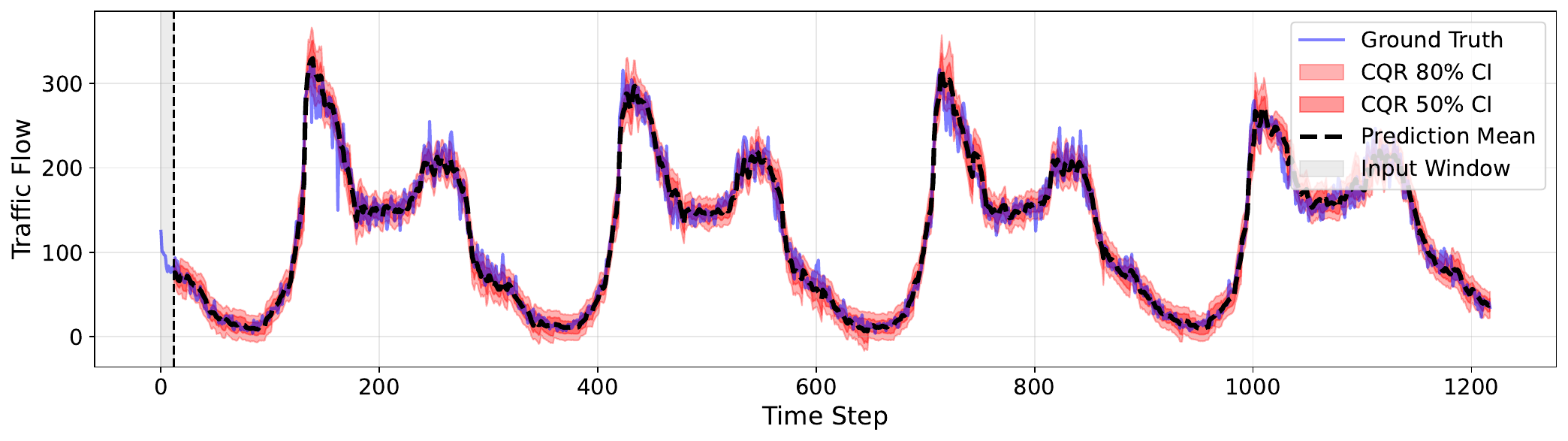}
    \caption{Extended Flow-CQR forecasts on PEMS03 with sliding-window aggregation across repeated peak-and-decay cycles. Shaded bands show the 80\% and 50\% prediction intervals.}
    \label{fig:uncertainty_extended}
\end{figure*}

For interval forecasts, we report empirical Coverage 80\%, Sharpness 80\%, Interval Score 80\%, Pinball Loss, and CRPS. Coverage is judged by closeness to the nominal 0.8 target, while sharpness should be interpreted only at comparable coverage~\citep{gneiting_probabilistic_2007}. Interval Score 80\% is the Winkler-style proper interval score, which rewards narrow intervals but penalizes misses~\citep{bracher_evaluating_2021,gneiting_strictly_2007}. Pinball Loss averages the lower and upper quantile losses at $\beta=0.1$ and $\beta=0.9$~\citep{romano_conformalized_2019}, which equals one-twentieth of Interval Score 80\% for this interval. CRPS is evaluated with the closed-form Gaussian scoring rule~\citep{gneiting_strictly_2007}. Sampling-based methods use the sample mean and standard deviation, while calibrated conformal intervals use a Gaussian-equivalent scale derived from the conformal half-width.
\begin{itemize}
    \item \emph{MC Dropout} samples with test-time dropout.
    
    \item \emph{Input Perturbation} adds Gaussian noise to the standardized input observations and reruns the model.
    
    \item \emph{Flow Latent Sampling} perturbs the flow state and decodes empirical quantiles (Algorithm~\ref{alg:uq}).

    \item \emph{Split Conformal} places a calibrated constant-width interval around the flow mean (Algorithm~\ref{alg:conformal}).
    
    \item \emph{Flow-CQR} conformalizes the latent-sampling quantiles using the validation split (Algorithm~\ref{alg:cqr}).

\end{itemize}
The first three are uncalibrated interval baselines. Proposition~\ref{prop:conformal} gives the marginal-coverage guarantee for the two conformal procedures under its score-exchangeability condition.

\begin{table*}[!htb]
\scriptsize\centering\captionsetup{skip=5pt}
\caption{PEMS03 noise sensitivity. Values report mean and standard deviation over five sampling seeds of one trained checkpoint, with 20 samples per window and stride 12. 
Coverage closer to 0.8 is better. $\downarrow$ indicates lower is better. 
(\textbf{Best} and \underline{second-best} results are indicated.)
}
\label{tab:sensitivity}
\begin{tabular}{@{}ll*{5}{C{2.5cm}}@{}}
\toprule
Noise & Method & Coverage 80\% & Sharpness 80\% $\downarrow$ & Interval Score 80\% $\downarrow$ & Pinball Loss $\downarrow$ & CRPS $\downarrow$ \\
\midrule
\multirow{5}{*}{0.1}
 & MC Dropout & 0.117 \std{0.000} & \underline{5.725 \std{0.014}} & 140.183 \std{0.029} & 7.009 \std{0.001} & 14.882 \std{0.003} \\
 & Input Perturbation & 0.313 \std{0.001} & 14.323 \std{0.016} & 119.382 \std{0.152} & 5.969 \std{0.008} & 13.807 \std{0.015} \\
 & Flow Latent Sampling & 0.020 \std{0.000} & \textbf{0.959 \std{0.001}} & 157.608 \std{0.004} & 7.880 \std{0.000} & 15.917 \std{0.000} \\
 & Split Conformal & \textbf{0.806 \std{0.000}} & 51.129 \std{0.002} & \underline{84.934 \std{0.001}} & \underline{4.247 \std{0.000}} & \underline{12.175 \std{0.000}} \\
 & Flow-CQR & \underline{0.806 \std{0.000}} & 50.998 \std{0.004} & \textbf{84.575 \std{0.003}} & \textbf{4.229 \std{0.000}} & \textbf{12.154 \std{0.000}} \\
\midrule
\multirow{5}{*}{0.5}
 & MC Dropout & 0.117 \std{0.000} & \underline{5.725 \std{0.014}} & 140.183 \std{0.029} & 7.009 \std{0.001} & 14.882 \std{0.003} \\
 & Input Perturbation & 0.723 \std{0.001} & 58.095 \std{0.129} & 100.561 \std{0.225} & 5.028 \std{0.011} & 14.704 \std{0.040} \\
 & Flow Latent Sampling & 0.090 \std{0.000} & \textbf{4.260 \std{0.008}} & 145.444 \std{0.025} & 7.272 \std{0.001} & 15.210 \std{0.002} \\
 & Split Conformal & \textbf{0.806 \std{0.000}} & 51.127 \std{0.008} & \underline{84.886 \std{0.008}} & \underline{4.244 \std{0.000}} & \underline{12.169 \std{0.001}} \\
 & Flow-CQR & \underline{0.807 \std{0.000}} & 50.669 \std{0.012} & \textbf{83.500 \std{0.010}} & \textbf{4.175 \std{0.001}} & \textbf{12.087 \std{0.001}} \\
\midrule
\multirow{5}{*}{1.0}
 & MC Dropout & 0.117 \std{0.000} & \textbf{5.725 \std{0.014}} & 140.183 \std{0.029} & 7.009 \std{0.001} & 14.882 \std{0.003} \\
 & Input Perturbation & 0.875 \std{0.001} & 106.734 \std{0.475} & 127.355 \std{0.268} & 6.368 \std{0.013} & 18.557 \std{0.052} \\
 & Flow Latent Sampling & 0.168 \std{0.000} & \underline{8.009 \std{0.010}} & 133.573 \std{0.032} & 6.679 \std{0.002} & 14.542 \std{0.003} \\
 & Split Conformal & \textbf{0.807 \std{0.000}} & 51.280 \std{0.010} & \underline{85.002 \std{0.018}} & \underline{4.250 \std{0.001}} & \underline{12.184 \std{0.003}} \\
 & Flow-CQR & \underline{0.808 \std{0.000}} & 50.558 \std{0.022} & \textbf{82.695 \std{0.017}} & \textbf{4.135 \std{0.001}} & \textbf{12.049 \std{0.002}} \\
\midrule
\multirow{5}{*}{5.0}
 & MC Dropout & 0.117 \std{0.000} & \textbf{5.725 \std{0.014}} & 140.183 \std{0.029} & 7.009 \std{0.001} & 14.882 \std{0.003} \\
 & Input Perturbation & 0.986 \std{0.000} & 504.340 \std{1.297} & 507.947 \std{1.313} & 25.397 \std{0.066} & 64.169 \std{0.306} \\
 & Flow Latent Sampling & 0.386 \std{0.001} & \underline{21.105 \std{0.025}} & 113.870 \std{0.112} & 5.694 \std{0.006} & 13.983 \std{0.010} \\
 & Split Conformal & \textbf{0.810 \std{0.000}} & 55.822 \std{0.035} & \underline{91.884 \std{0.051}} & \underline{4.594 \std{0.003}} & \underline{13.133 \std{0.007}} \\
 & Flow-CQR & \underline{0.813 \std{0.000}} & 54.966 \std{0.034} & \textbf{87.268 \std{0.040}} & \textbf{4.363 \std{0.002}} & \textbf{12.886 \std{0.005}} \\
\midrule
\multirow{5}{*}{10.0}
 & MC Dropout & 0.117 \std{0.000} & \textbf{5.725 \std{0.014}} & 140.183 \std{0.029} & 7.009 \std{0.001} & 14.882 \std{0.003} \\
 & Input Perturbation & 0.992 \std{0.000} & 1008.641 \std{2.579} & 1012.000 \std{2.578} & 50.600 \std{0.129} & 125.426 \std{0.440} \\
 & Flow Latent Sampling & 0.412 \std{0.001} & \underline{24.030 \std{0.033}} & 116.576 \std{0.084} & 5.829 \std{0.004} & 14.540 \std{0.010} \\
 & Split Conformal & \textbf{0.813 \std{0.000}} & 59.110 \std{0.028} & \underline{96.697 \std{0.042}} & \underline{4.835 \std{0.002}} & \underline{13.834 \std{0.007}} \\
 & Flow-CQR & \underline{0.815 \std{0.000}} & 58.155 \std{0.019} & \textbf{91.623 \std{0.023}} & \textbf{4.581 \std{0.001}} & \textbf{13.564 \std{0.005}} \\
\bottomrule
\end{tabular}
\end{table*}

Table~\ref{tab:uq-all-datasets} extends the uncertainty evaluation to PEMS03, PEMS04, PEMS07, and PEMS08. Flow-CQR remains near the 80\% target and achieves the lowest interval score on all four datasets.
In contrast, MC Dropout and Flow Latent Sampling under-cover, while Input Perturbation tends to over-cover with wider intervals. This pattern suggests that conformalizing flow-derived quantiles improves calibration while preserving adaptive interval widths.

Figures~\ref{fig:uncertainty} and~\ref{fig:uncertainty_extended} show qualitative PEMS03 Flow-CQR intervals over a local window and a longer multi-cycle segment, using 12 input steps, 12 output steps, and sliding-window aggregation over the test sequence.

\subsection{Noise Scale Sensitivity}\label{sec:sigma}

The sampling-based uncertainty procedures from Section~\ref{sec:uq} depend on the perturbation scale $\sigma$. Table~\ref{tab:sensitivity} reports the PEMS03 sensitivity analysis for five interval methods, with metrics averaged over sensors. 
Coverage is reported relative to the 80\% target, so values closer to 0.8 indicate better calibration. CRPS uses the Gaussian-equivalent proxy described in Section~\ref{sec:uq}. Because this proxy only approximates the conformal bands, we treat Interval Score 80\% as the primary assumption-free interval metric.

MC Dropout serves as a fixed stochastic-dropout reference and does not use the perturbation scale. Input Perturbation is highly sensitive to $\sigma$, with coverage and interval width changing substantially as the noise scale grows. Flow Latent Sampling remains much sharper but under-covered without calibration. Split Conformal and Flow-CQR keep coverage near the target across noise scales, and Flow-CQR consistently gives a lower interval score (and hence Pinball Loss) than the mean-centered conformal band. At $\sigma=1.0$, Flow-CQR lowers the interval score from 85.00 to 82.70 at nearly identical coverage (0.808 versus 0.807).

\section{Discussion}\label{sec:discussion}

\subsection{Runtime Scope}\label{sec:runtime_scope}
The Coupling Flow temporal module is solver-free relative to differential-equation-based modules because its local pass does not repeatedly evaluate a dynamics function. While Neural ODEs require $O(N_f)$ function evaluations, where $N_f$ depends on solver tolerance and integration steps~\citep{chen_neural_2018}, Coupling Flow uses $O(M)$ operations for $M$ coupling layers fixed at design time~\citep{bilos_neural_2021}. Therefore, the module cost is fixed by design rather than by adaptive solver behavior.

Tables~\ref{tab:forward-runtime} and~\ref{tab:solver-latency-comparison} examine runtime performance from different perspectives. Table~\ref{tab:forward-runtime} reports end-to-end inference latency on PEMS03 using an RTX 3090 GPU. Relative latency is normalized by TC-GNN-Flow. Compared with the solver-based STGODE, which has a similar parameter count, TC-GNN-Flow reduces forward latency from 46.00 to 13.09 ms per batch.
\begin{table}[!htb]
\scriptsize\centering\captionsetup{skip=5pt}
\caption{Forward latency on PEMS03. Values report inference-only latency as mean and standard deviation over five repeated runs.
}
\label{tab:forward-runtime}
\begin{tabular}{@{}lccc@{}}
\toprule
\textbf{Method} & \textbf{Parameters} & \textbf{Latency (ms/batch)} & \textbf{Latency ratio} \\
\midrule
Graph WaveNet & 279,620 & 11.40 \std{0.02} & 0.87$\times$ \\
STGCN & 323,340 & 20.17 \std{0.39} & 1.54$\times$ \\
AGCRN~\citep{bai_adaptive_2020} & 749,320 & 27.89 \std{0.09} & 2.13$\times$ \\
STGODE & 714,036 & 46.00 \std{0.18} & 3.51$\times$ \\
\midrule
\textbf{TC-GNN-Flow} & 670,514 & 13.09 \std{0.32} & 1.00$\times$ \\
\bottomrule
\end{tabular}
\end{table}

Table~\ref{tab:solver-latency-comparison} isolates the temporal module under parameter-matched settings with $B=32$, $T+\tau=24$, and $d=128$.
Differential-equation-based replacements repeatedly evaluate a dynamics function, whereas the Coupling Flow module applies a fixed-depth transformation in a single pass. The observed latency pattern is consistent with this solver-free design.
\begin{table}[!htb]
\scriptsize\centering\captionsetup{skip=5pt}
\caption{Parameter-matched temporal-block latency. Values report latency as mean and standard deviation over five repeated runs. Each run averages 100 measured iterations. 
}
\label{tab:solver-latency-comparison}
\begin{tabular}{@{}lccc@{}}
\toprule
\textbf{Block} & \textbf{Parameters} & \textbf{Latency (ms)} & \textbf{Slowdown} \\
\midrule
Neural ODE Euler (12 steps) & 132,096 & 4.94 \std{0.07} & 3.46$\times$ \\
Neural ODE Dopri5 (adaptive) & 132,096 & 8.31 \std{0.17} & 5.83$\times$ \\
Neural SDE Euler (12 steps) & 148,608 & 10.00 \std{0.12} & 7.01$\times$ \\
\midrule
\textbf{Coupling Flow} & 149,760 & 1.43 \std{0.02} & 1.00$\times$ \\
\bottomrule
\end{tabular}
\end{table}

\subsection{Limitations}\label{sec:limitations}
The learned relational matrices encode dependence among representation channels. The PEMS03 visualization in Figure~\ref{fig:motivation} illustrates why relational structure is useful. The model estimates correlations after sensor observations are mapped into a learned sequence representation. This design removes the need for a predefined topology, although the Pearson-based relation remains symmetric and parameter-free.

Flow-CQR calibration on chronological validation and test splits is sensitive to validation-to-test drift~\citep{oliveira_split_2024,barber_conformal_2023}.
Finally, the runtime evidence isolates inference behavior under fixed hardware, batch shape, and implementation choices. The empirical scope is also limited to regularly sampled PeMS sensor networks with fixed node sets.

\section{Conclusion}\label{sec:conclusion}

We presented TC-GNN-Flow, a framework for multivariate traffic forecasting that combines a graph-based encoder with invertible temporal transformations. 
The encoder estimates relational structure from data, while the Coupling Flow provides solver-free temporal projection.

Experiments on four PeMS datasets report lower MAE/MAPE than the listed baselines and lower temporal-module latency in a parameter-matched comparison. 
The flow-based temporal module often has lower error than linear projection, and TC-GNN is usually lower-error than a standard GNN encoder, while some dataset-metric combinations favor alternatives. 
Flow-CQR reports empirical coverage close to nominal and the lowest interval score on four PeMS datasets. Input Perturbation and Flow Latent Sampling serve as uncalibrated interval baselines.

TC-GNN-Flow combines competitive point accuracy, fixed-depth temporal inference, and calibrated prediction intervals in a single forecasting pipeline.
Future work should extend the evaluation to non-exchangeable conformal procedures, capacity-matched non-invertible temporal modules under the same Flow-CQR calibration, irregularly sampled networks, changing sensor sets, and relational operators that capture non-linear or asymmetric dependence.

\appendices

\section{Uncertainty Quantification Procedures}\label{app:algorithm}

This appendix details the interval procedures evaluated in Section~\ref{sec:uq} and the perturbation sensitivity in Section~\ref{sec:sigma}. All use the same trained TC-GNN-Flow forecasting model but enter the pipeline at different points.

\begin{algorithm}[!htbp]
\footnotesize
\caption{Flow Latent Sampling Intervals}
\label{alg:uq}
\begin{algorithmic}[1]
\REQUIRE Input windows $\mX$, trained encoder $g_\theta$, Coupling Flow $F_\theta$, decoder $d_\theta$, perturbation scale $\sigma$, number of samples $N_s$, miscoverage level $\alpha$
\ENSURE Prediction mean $\bar{\mY}$, lower and upper quantiles $\mY_{\mathrm{lo}},\mY_{\mathrm{hi}}$
\STATE $\mH \leftarrow g_\theta(\mX)$
\STATE $\mZ \leftarrow F_\theta(\mH)$
\FOR{$i = 1, \ldots, N_s$}
  \IF{$i = 1$}
    \STATE $\tilde{\mZ}^{(i)} \leftarrow \mZ$
  \ELSE
    \STATE $\epsilon^{(i)} \sim \mathcal{N}(\vzero, \sigma^2 \mI)$
    \STATE $\tilde{\mZ}^{(i)} \leftarrow \mZ + \epsilon^{(i)}$
  \ENDIF
  \STATE $\hat{\mY}^{(i)} \leftarrow d_\theta\!\left(\text{LayerNorm}(\tilde{\mZ}^{(i)} + \mH)\right)$
\ENDFOR
\STATE $\bar{\mY} \leftarrow N_s^{-1}\sum_i \hat{\mY}^{(i)}$
\STATE $\mY_{\mathrm{lo}} \leftarrow \text{Quantile}_{\alpha/2}(\{\hat{\mY}^{(i)}\}_i)$
\STATE $\mY_{\mathrm{hi}} \leftarrow \text{Quantile}_{1-\alpha/2}(\{\hat{\mY}^{(i)}\}_i)$
\RETURN $\bar{\mY}$, $\mY_{\mathrm{lo}}$, $\mY_{\mathrm{hi}}$
\end{algorithmic}
\end{algorithm}

\begin{algorithm}[!htbp]
\footnotesize
\caption{Split Conformal Intervals}
\label{alg:conformal}
\begin{algorithmic}[1]
\REQUIRE Calibration targets $\{\vy_t^{\mathrm{cal}}\}_{t\in\mathcal{I}_{\mathrm{cal}}}$, latent-sampling means $\{\bar{\vy}_t^{\mathrm{cal}}\}_{t\in\mathcal{I}_{\mathrm{cal}}}$ and $\{\bar{\vy}_t^{\mathrm{test}}\}_{t\in\mathcal{I}_{\mathrm{test}}}$ from Algorithm~\ref{alg:uq}, miscoverage level $\alpha$
\ENSURE Prediction intervals $\{[L_{t,s}, U_{t,s}]\}$ for scalar output coordinates $s$
\FOR{output coordinate $s$}
  \STATE $\mathcal{R}_s \leftarrow \{|y_{t,s}^{\mathrm{cal}}-\bar{y}_{t,s}^{\mathrm{cal}}| \mid t \in \mathcal{I}_{\mathrm{cal}}\}$
  \STATE $j_s \leftarrow \min\{\lceil (|\mathcal{R}_s| + 1)(1-\alpha) \rceil,\,|\mathcal{R}_s|\}$
  \STATE $\hat{q}_\alpha^{(s)} \leftarrow$ the $j_s$-th smallest value in $\mathcal{R}_s$
\ENDFOR
\FOR{$t \in \mathcal{I}_{\mathrm{test}}$}
  \FOR{output coordinate $s$}
    \STATE $L_{t,s} \leftarrow \bar{y}_{t,s}^{\mathrm{test}}-\hat{q}_\alpha^{(s)}$
    \STATE $U_{t,s} \leftarrow \bar{y}_{t,s}^{\mathrm{test}}+\hat{q}_\alpha^{(s)}$
  \ENDFOR
\ENDFOR
\RETURN $\{[L_{t,s}, U_{t,s}]\}_{t,s}$
\end{algorithmic}
\end{algorithm}

\begin{algorithm}[!htbp]
\footnotesize
\caption{Flow-CQR Intervals}
\label{alg:cqr}
\begin{algorithmic}[1]
\REQUIRE Calibration targets $\{y_{t,s}^{\mathrm{cal}}\}_{t\in\mathcal{I}_{\mathrm{cal}}}$, calibration quantiles $[\ell_{t,s}^{\mathrm{cal}},u_{t,s}^{\mathrm{cal}}]$, test quantiles $[\ell_{t,s}^{\mathrm{test}},u_{t,s}^{\mathrm{test}}]$ from Algorithm~\ref{alg:uq} ($\ell=\widehat{Q}_{\alpha/2}$, $u=\widehat{Q}_{1-\alpha/2}$), miscoverage level $\alpha$
\ENSURE Prediction intervals $\{[L_{t,s}, U_{t,s}]\}$ for scalar output coordinates $s$
\FOR{output coordinate $s$}
  \STATE $\mathcal{E}_s \leftarrow \{\max(\ell_{t,s}^{\mathrm{cal}}-y_{t,s}^{\mathrm{cal}},\, y_{t,s}^{\mathrm{cal}}-u_{t,s}^{\mathrm{cal}}) \mid t \in \mathcal{I}_{\mathrm{cal}}\}$
  \STATE $j_s \leftarrow \min\{\lceil (|\mathcal{E}_s| + 1)(1-\alpha) \rceil,\,|\mathcal{E}_s|\}$
  \STATE $\hat{e}_\alpha^{(s)} \leftarrow$ the $j_s$-th smallest value in $\mathcal{E}_s$
\ENDFOR
\FOR{$t \in \mathcal{I}_{\mathrm{test}}$}
  \FOR{output coordinate $s$}
    \STATE $L_{t,s} \leftarrow \ell_{t,s}^{\mathrm{test}}-\hat{e}_\alpha^{(s)}$
    \STATE $U_{t,s} \leftarrow u_{t,s}^{\mathrm{test}}+\hat{e}_\alpha^{(s)}$
  \ENDFOR
\ENDFOR
\RETURN $\{[L_{t,s}, U_{t,s}]\}_{t,s}$
\end{algorithmic}
\end{algorithm}

\textbf{MC Dropout} keeps dropout active at test time and forms empirical-quantile intervals from $N_s$ repeated stochastic forward passes~\citep{gal_dropout_2016}. It is a sampling-based interval baseline without a finite-sample coverage guarantee.

\textbf{Input Perturbation} adds Gaussian noise $\epsilon\sim\mathcal{N}(\vzero,\sigma^2\mI)$ to the standardized observations $\mX$, reruns the full encoder, flow, and decoder pipeline $N_s$ times, and reports the predictive mean and per-coordinate empirical $\alpha/2$ and $1-\alpha/2$ sample quantiles. 

\textbf{Flow Latent Sampling} perturbs the Coupling Flow state $\vz=F(\vh)$, where $\vh$ is the encoded representation entering the flow module,
\begin{equation}
\begin{aligned}
\tilde{\vz}^{(i)} &= \vz + \epsilon^{(i)}, \qquad i=1,\dots,N_s,\\
\epsilon^{(1)} &= \vzero, \quad \epsilon^{(i)} \sim \mathcal{N}(\vzero, \sigma^2 \mI),\quad i=2,\dots,N_s,
\end{aligned}
\label{eq:latent_perturb}
\end{equation}
decodes each perturbed state through the residual head, $\hat{\vy}^{(i)}=\mathrm{Decoder}(\mathrm{LayerNorm}(\tilde{\vz}^{(i)}+\vh))$, and reports the predictive mean and per-coordinate empirical-quantile interval
\begin{equation}
\bar{\vy} = \frac{1}{N_s}\sum_{i=1}^{N_s}\hat{\vy}^{(i)},
\qquad
I^{(s)}_{1-\alpha} = \Big[\hat{Q}_{\alpha/2},\,\hat{Q}_{1-\alpha/2}\Big]\big(\{\hat{y}^{(s,i)}\}_{i}\big),
\label{eq:latent_interval}
\end{equation}
where $\hat{Q}_\beta$ is the empirical $\beta$-quantile across samples (Algorithm~\ref{alg:uq}). It is reported as an uncalibrated interval baseline.

Algorithm~\ref{alg:uq} reuses $\mH$ and $\mZ$ across all $N_s$ predictions. The encoder and Coupling Flow are evaluated once per input window, while residual normalization and decoding are repeated for each sample. Input Perturbation instead reevaluates the full model for every noisy input.

\textbf{Split Conformal} (Algorithm~\ref{alg:conformal}) computes residual quantiles on the validation split using the latent-sampling mean forecast and attains the marginal guarantee of Proposition~\ref{prop:conformal} under exchangeability.

\textbf{Flow-CQR} (Algorithm~\ref{alg:cqr}) bridges the two by conformalizing the Flow Latent Sampling quantiles (conformalized quantile regression~\citep{romano_conformalized_2019}). It adjusts the per-window latent interval $[\ell,u]$ with the conformal quantile of the CQR nonconformity score $\max(\ell-y,\,y-u)$, retaining the latent's adaptive shape. Under exchangeability, the calibrated interval inherits the same marginal conformal coverage statement as Split Conformal.

Algorithms~\ref{alg:conformal} and~\ref{alg:cqr} apply one calibration correction per scalar output coordinate, shared across test windows. Split Conformal centers its band on the sampled mean. Flow-CQR adjusts both sampled quantile endpoints, preserving differences in interval width between windows. Calibration fits these corrections using validation targets and the existing forecast samples.

\section*{Acknowledgment}
The author used commercial large language models (LLMs) to assist with language editing, grammar checking, and LaTeX formatting. The author reviewed the final manuscript and takes full responsibility for its content.

Dr. YongKyung Oh was supported by the Basic Science Research Program through the National Research Foundation of Korea (NRF) funded by the Ministry of Education (RS-2024-00407852).

{\small
\FloatBarrier
\bibliographystyle{IEEEtranN}
\bibliography{references}
}

\end{document}